\pdfoutput=1
\documentclass[letterpaper, 10 pt, conference]{ieeeconf}
\makeatletter
\def\endfigure{\end@float}
\makeatother
\IEEEoverridecommandlockouts
\usepackage{amsmath,amsfonts,amssymb,bm}
\usepackage{array}
\usepackage{textcomp}
\usepackage{stfloats}
\usepackage{url}
\usepackage{graphicx}
\usepackage{cite}
\usepackage{multirow}
\usepackage{booktabs}
\usepackage{colortbl}
\usepackage{times}
\usepackage{xcolor}
\usepackage{hyperref}
\hypersetup{colorlinks=true, urlcolor=blue, linkcolor=black, citecolor=black}

\title{\LARGE \bf
SnakeVLA: A Vision-Language-Action Model for Snake Robots
}

\author{Yongdong Wang$^{1,2\ast}$, Yuya Shimizu$^{1}$,
Yusheng Wang$^{2}$,
Jiaxu Wu$^{2}$,
Tetsushi Kamegawa$^{1}$,
Yuichiro Toda$^{1}$,\\
Wei Wu$^{3}$,
Shengbo Eben Li$^{3}$,
Hajime Asama$^{4,2}$,
Atsushi Yamashita$^{2}$
and Takayuki Matsuno$^{1}$
\thanks{$^{1}$Yongdong Wang, Yuya Shimizu, Tetsushi Kamegawa, Yuichiro Toda and Takayuki Matsuno are with Okayama University, Okayama 700-8530, Japan}%
\thanks{$^{2}$Yongdong Wang, Yusheng Wang, Jiaxu Wu, Hajime Asama and Atsushi Yamashita are with The University of Tokyo, Tokyo 113-8656, Japan}%
\thanks{$^{3}$Wei Wu and Shengbo Eben Li are with Tsinghua University, Beijing 100084, China}%
\thanks{$^{4}$Hajime Asama is with Waseda University, Tokyo 162-0041, Japan}%
\thanks{\raggedright Project Webpage: \href{https://snakevla.github.io/}{snakevla.github.io}}
\thanks{\raggedright $^{\ast}$Correspondence to {\tt\small ywang@okayama-u.ac.jp, wangyongdong@robot.t.u-tokyo.ac.jp}}%
}

\begin{document}

\maketitle
\thispagestyle{empty}
\pagestyle{empty}

\begin{abstract}
Vision-Language-Action (VLA) models for wheeled, legged and aerial robots generally assume a base that carries the camera and follows a velocity command.
Snake robots, which can enter narrow spaces in collapsed buildings, have no such base, and their joints swing the camera during locomotion.
In this paper, we present SnakeVLA, the first VLA model for snake robots.
A vision-language model trained from the low viewpoint of the snake robot finds the target of a natural language instruction in the image of the head camera. The target is expressed with respect to the axis of the whole body, which compensates for the swing of the camera, and a single whole-body policy moves all joints toward it.
We also present RubbleRoom, a dataset of 7,198 intact and collapsed indoor scenes with people.
In held-out houses of RubbleRoom, SnakeVLA reaches the target person in 64.8\% of the trials, compared with 35.1\% when the vision-language model is not fine-tuned and 2.9\% for the best of four existing vision-language navigation models.
SnakeVLA is trained entirely in simulation and is successfully transferred zero-shot to a real snake robot.
\end{abstract}

\section{Introduction}
\label{sec:introduction}

\begin{figure}[t]
    \centering
    \includegraphics[width=\linewidth]{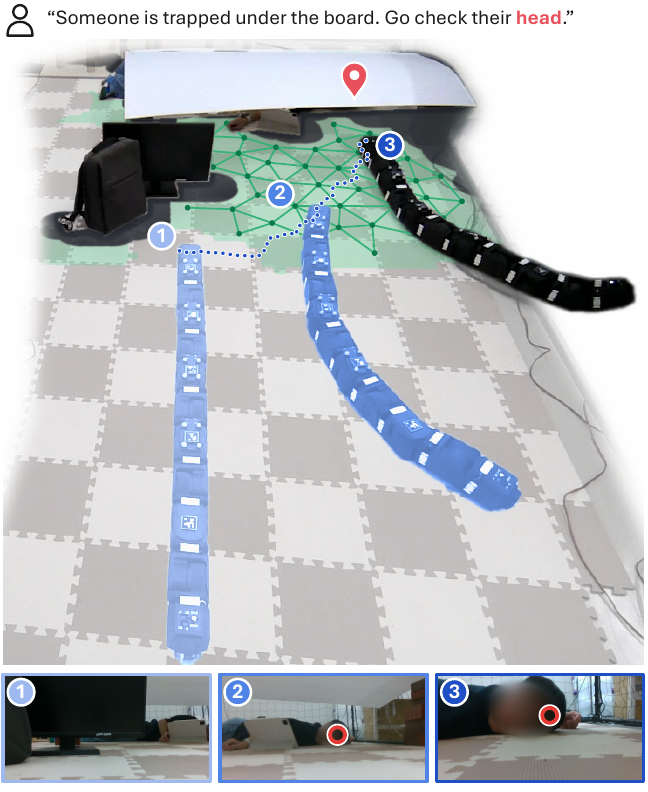}
    \caption{SnakeVLA guides a real snake robot to the target of a natural language instruction. The target is the head of a person under a board, which is mostly occluded at the start (1) and visible from the later positions (2, 3). At (3), the front part of the robot is under the board. The robot is colored in blue at (1) and (2) and in black at (3). The lower images were taken by the head camera at (1), (2) and (3), and the red circles are the pixels given by SnakeVLA. The dotted line is the path of the head. The green area and graph are the free floor and the Growing Neural Gas (GNG) in the map computed from the recorded images, and the black areas cannot be passed because of obstacles.}
    \label{fig:teaser}
\end{figure}

Snake robots have long and thin bodies with many joints, and they can enter narrow and collapsed environments that are difficult for wheeled and legged robots.
After the 2017 Mexico City earthquake, a snake robot was sent into a collapsed building and provided a camera view of two voids that conventional search cameras could not access \cite{whitman2018snake}.
However, the robot was teleoperated by researchers with a joystick. Whitman et al. reported that rescue workers could not operate it effectively on site, and pointed out the need for a middle layer of autonomy between the commands of an operator and the control of the joints \cite{whitman2018snake}.
If a snake robot understands language, a rescue worker can simply describe the target, and the robot autonomously moves to it, as shown in Fig.~\ref{fig:teaser}.

Vision-and-Language Navigation (VLN) requires a robot to move in an unseen environment according to a natural language instruction \cite{anderson2018vision}.
With the progress of Vision-Language-Action (VLA) models, VLN has been extended from wheeled robots to legged robots \cite{cheng2025navila} and aerial robots \cite{sun2026autofly}.
These models generally output a velocity command or a waypoint, and a low-level controller moves the base of the robot, which carries the camera.
In this paper, we introduce VLN to snake robots.

\begin{figure*}[t]
    \centering
    \includegraphics[width=\textwidth]{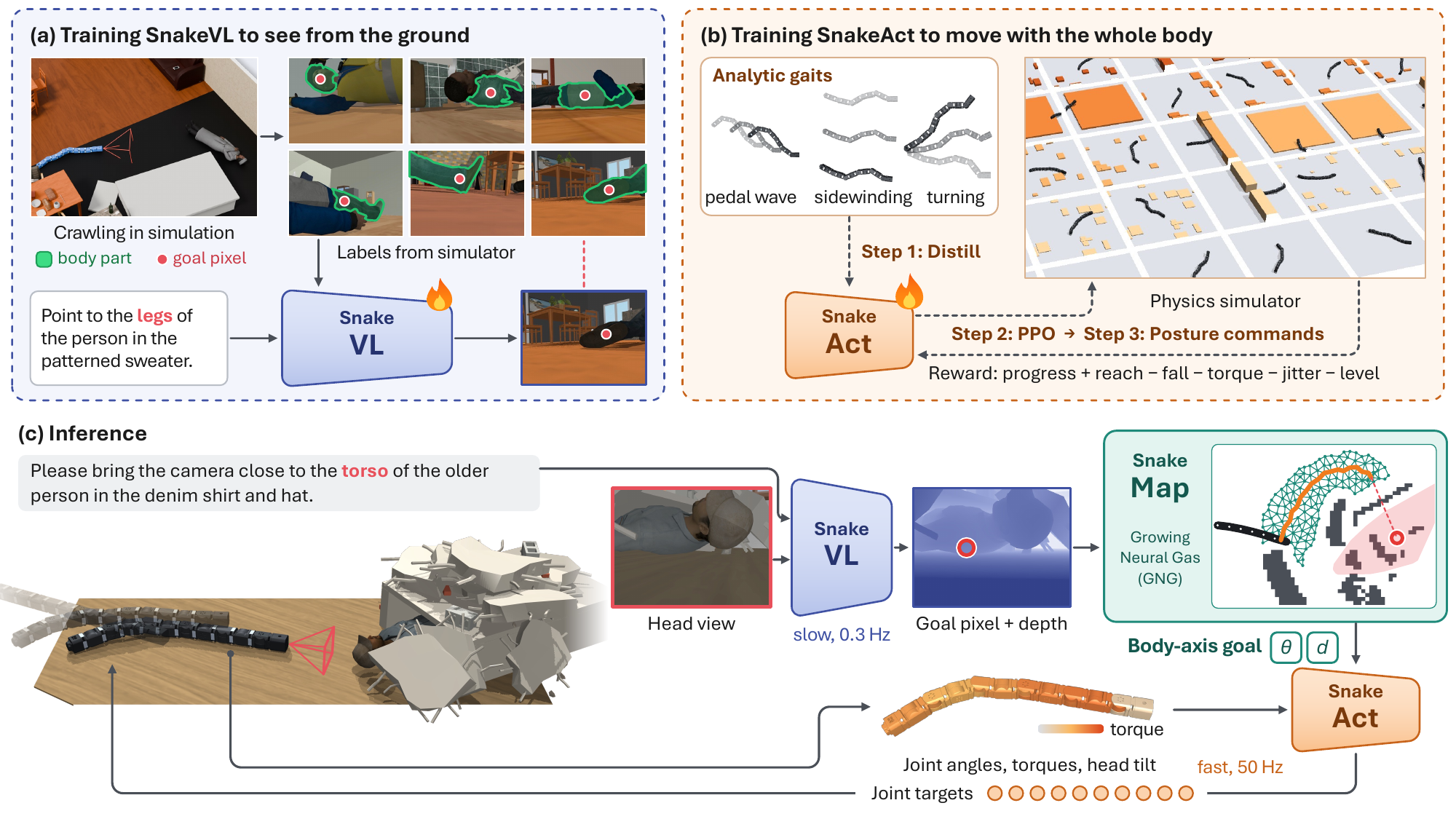}
    \caption{Overall framework of SnakeVLA. SnakeVL and SnakeAct are trained separately. (a) SnakeVL is trained with images of the head camera of the simulated snake robot, and the labels are generated by the simulator. (b) SnakeAct is distilled from analytic gaits, improved with PPO, and then trained to follow posture commands. The flame icons denote the trained modules. (c) During inference, SnakeVL points to the target of the instruction in the head camera image. SnakeMap places the target in a map made from the depth image and gives the body-axis goal $(\theta, d)$. A path can also be planned on a Growing Neural Gas (GNG). SnakeAct generates the target angles of all joints.}
    \label{fig:overview}
\end{figure*}

A snake robot moves by changing the shape of its whole body, and the joints that propel the body also carry the camera.
Therefore, the head swings in every cycle of the motion, whereas the direction of the overall shape changes much less.
The body can also travel in various directions. In sidewinding, the robot travels almost perpendicular to its body axis.
To describe such motions, Rollinson et al. proposed the virtual chassis, a body frame that is aligned with the overall shape of a snake robot instead of a single link \cite{rollinson2012virtual}. Travers et al. introduced a middle layer between planning and control to coordinate many joints \cite{travers2016shape}.
Inspired by these studies, we use the axis of the whole body to connect language with the motion of the joints.

We present SnakeVLA, a VLA model that guides a snake robot by natural language. To the best of our knowledge, SnakeVLA is the first VLA model for snake robots. As shown in Fig.~\ref{fig:overview}, it locates the target in the image of the head camera and controls all joints according to the position of the target relative to the body axis.
The target is found by SnakeVL, which is fine-tuned from a pretrained Vision-Language Model (VLM) with images that are rendered from the head camera of the snake robot, about 6 cm above the ground.
SnakeMap then expresses the target with respect to the body axis by using the depth image. The direction and the distance of the target, which we call the body-axis goal, serve as a middle layer between language and joints. Since the target and the body axis are both measured from the head, this goal is not affected by the swing of the head.
Given the body-axis goal, SnakeAct, a single whole-body policy, generates the target angles of all joints. SnakeAct is distilled from analytic gaits for forward, sideways and turning motions, and is improved by reinforcement learning.

VLN datasets are generally built from intact houses and viewed from the height of a person. We therefore present RubbleRoom, which contains 7,198 indoor scenes with people in intact houses, among debris and under fallen slabs.
In 249 held-out houses of RubbleRoom, SnakeVLA reaches the target person in 64.8\% of the trials, compared with 35.1\% when the pretrained VLM is used without fine-tuning and 2.9\% for the best of four existing VLN models for other robots.
SnakeVLA is trained entirely in simulation and is deployed zero-shot on a real snake robot with 10 joints, without fine-tuning on real-world data.

Our contributions are as follows:

(1) We propose SnakeVLA, the first VLA model for snake robots. The target of an instruction is found by a VLM in the images of the head camera and is expressed with respect to the body axis. A single whole-body policy then moves all joints toward the target.

(2) We construct RubbleRoom, a dataset of 7,198 intact and collapsed indoor scenes with people, for training and evaluating the navigation of snake robots by language.

(3) The experiments in 249 held-out houses show that SnakeVLA outperforms four existing VLN models, and an ablation confirms the effects of the body axis, the whole-body policy and the training of SnakeVL. We also achieve zero-shot sim-to-real transfer of SnakeVLA to a real snake robot.

\section{Related Work}
\label{sec:related}

\subsection{Vision-and-Language Navigation}
Anderson et al. introduced VLN, in which an agent follows an instruction in panoramic images of real buildings \cite{anderson2018vision}, and Krantz et al. extended it to continuous environments \cite{krantz2020beyond}.
VLMs have recently been applied to this task. NaVid plans the next step from the video of a single camera \cite{zhang2024navid}, StreamVLN processes the video as a stream \cite{wei2026streamvln}, and DualVLN combines a slow VLM with a fast policy \cite{wei2025ground}.
VLN has also been studied for aerial robots. Liu et al. proposed AerialVLN, a task for Unmanned Aerial Vehicles (UAVs) in outdoor environments \cite{liu2023aerialvln}, and Wang et al. presented a platform and a dataset with realistic flight control \cite{wang2025towards}.
Wang et al. evaluated VLN methods on wheeled, quadruped and humanoid robots in a physics simulator, and reported that the performance decreases significantly because of the limited view, collisions and falls \cite{wang2025rethinking}.
This result shows that the body of the robot has to be considered in VLN. A snake robot moves close to the ground and under obstacles, and both its viewpoint and its motion differ from those of these robots.

\subsection{VLA Models for Different Robots}
Language models were first connected to robots through skills or motion patterns. SayCan selects from a library of skills according to the instruction \cite{ichter2023do}, and SayTap converts an instruction into foot contact patterns of a quadruped robot \cite{tang2023saytap}.
VLA models, which also use images, were first developed for robot arms, such as RT-2 \cite{brohan2023rt}, OpenVLA \cite{kim2025openvla} and $\pi_0$ \cite{black2025pi0}.
They have since been proposed for other robots.
For quadruped robots, QUAR-VLA outputs commands of the body \cite{ding2024quar}, and NaVILA generates mid-level actions in language, which are executed by a locomotion policy \cite{cheng2025navila}.
For humanoid robots, LeVERB connects a vision-language model with a whole-body controller \cite{xue2025leverb}.
For aerial robots, AutoFly was proposed for the autonomous navigation of a UAV in the wild \cite{sun2026autofly}.
For soft robot arms, SWIM was proposed for whole-body manipulation \cite{liu2026swim}, and Su et al. reported that VLA models of rigid arms fail on a soft arm without fine-tuning because of the difference in the body \cite{su2025bridging}.
Several studies use a pixel in the image to connect a VLM with a controller \cite{hu2025see,castro2026vamos,wei2025ground,bao2026goal2pixel}. However, these controllers follow a velocity command or a path of the base, and they assume that the camera faces a known direction of this base.
In contrast, a snake robot has no base, and its camera swings with the locomotion. We therefore use the axis of the whole body as the reference of the goal.

\subsection{Snake Robots}
Hirose observed biological snakes, approximated their shape with the serpenoid curve, and developed the first snake robot \cite{hirose1993biologically}.
Since then, many gaits have been proposed for snake robots, such as sidewinding \cite{burdick1993sidewinding}, cylinder climbing with a helical shape \cite{kamegawa2009realization}, parameterized gaits for modular snake robots \cite{tesch2009parameterized}, and gaits that connect simple curve segments \cite{takemori2018gait, takemori2018ladder}.
To describe the motion of the whole body, Rollinson et al. proposed the virtual chassis, a body frame that is aligned with the overall shape of a snake robot and separates the internal motion of a gait from the external motion \cite{rollinson2012virtual}. Hatton and Choset introduced a choice of coordinates in which the body frame rotates very little in response to the change of the shape \cite{hatton2011geometric}.
To adapt the gaits to the environment, Travers et al. proposed shape-based compliance, which changes the shape of a snake robot by using the joint torques \cite{travers2016shape, travers2018shape}, and Wang et al. extended it to directional compliance \cite{wang2020directional}.
In our previous work, we proposed methods that use the joint states to adapt to crowded pipes \cite{wang_hybrid_2022} and random poles \cite{wang2023Joint}, \cite{wang2024fault}.
Learning-based methods have also been studied.
Sartoretti et al. trained decentralized controllers for a snake robot \cite{sartoretti2018distributed}.
Bing et al. trained a policy that maps camera images directly to joint positions to track a moving target \cite{bing2020perception}.
Liu et al. combined reinforcement learning with a central pattern generator for a soft snake robot \cite{liu2023cpg}.
Jiang et al. proposed a hierarchical reinforcement learning method with tactile perception \cite{jiang2024tactile}.
Tsuruhara et al. trained a policy with a three-dimensional pedal wave as a motion prior and verified it on challenging terrain \cite{tsuruhara2026learning}.
However, the goal is not specified by language in these methods.

For the visual navigation of a snake robot, Lim et al. proposed a head stabilizer with three degrees of freedom, which reduces the oscillation of the camera mechanically by using an Inertial Measurement Unit (IMU) and the direction of locomotion estimated by principal component analysis \cite{lim2026stabilization}. SnakeVLA compensates for the swing of the camera by the choice of the reference axis.

For the operation of snake robots by language, Casement et al. developed a voice user interface that matches spoken phrases with predefined commands \cite{casement2023vui}.
SnakeVLA identifies the goal from the instruction and the image of the onboard camera, and a learned policy moves the whole body toward it.

\section{RubbleRoom Dataset}
\label{sec:dataset}

\begin{figure*}[t]
    \centering
    \includegraphics[width=0.92\textwidth]{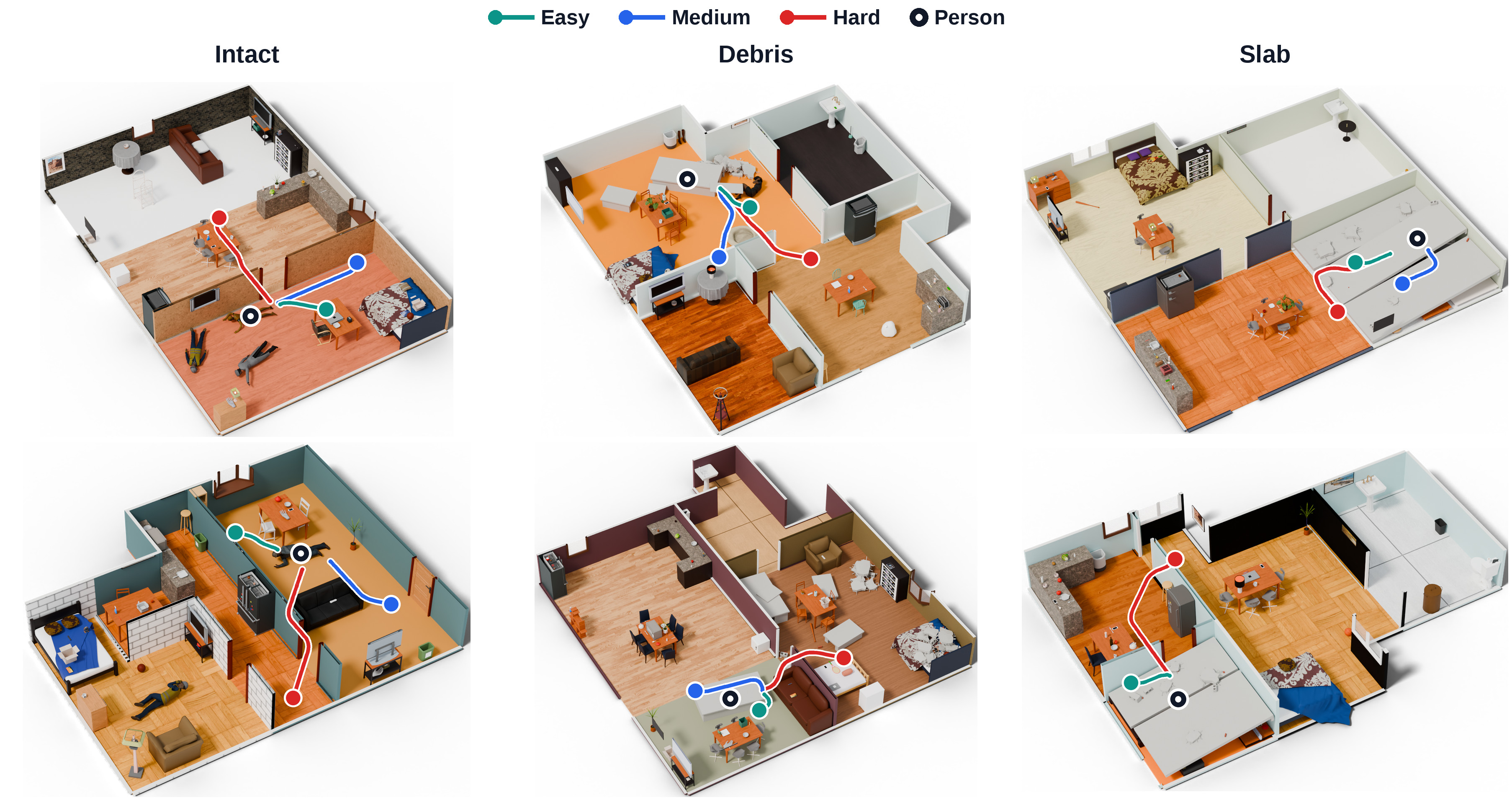}
    \caption{Examples of the RubbleRoom dataset. Intact: furnished houses without damage. Debris: a part of the house has collapsed. Slab: ceiling slabs have fallen and left low spaces under them. The lines are the paths from the start positions of Easy, Medium and Hard pairs to the person.}
    \label{fig:rubbleroom}
\end{figure*}

\subsection{Task}
An operator gives an instruction that contains a target, which is a person or a part of the body of a person, for example, ``Position yourself next to the person in the blue track jacket and baseball cap.''
The snake robot is required to move to the target, stop next to it and capture its image by using the head camera and the internal sensors. The map and the position of the target are not given.
A snake robot can bring its camera close to the head or the legs of a person lying under debris, so that a part of the body can also be specified as the target.

\subsection{Scenes}
The widely used VLN benchmarks are based on intact buildings \cite{anderson2018vision,krantz2020beyond}. Recently, navigation with VLMs has also been evaluated in indoor fires \cite{ding2026firenav} and in earthquake-damaged environments with outdated maps \cite{zhou2026mapnavbench}.
However, a snake robot in a disaster site moves through low spaces under debris, and its camera is a few centimeters above the ground. Therefore, we built RubbleRoom.
As shown in Fig.~\ref{fig:rubbleroom} and Table~\ref{tab:rubbleroom}, it contains 7,198 scenes in three groups: Intact, Debris and Slab.

The 1,097 furnished houses and rooms are taken from iTHOR and ProcTHOR \cite{kolve2017ai2,deitke2022procthor,kim2026molmospaces}. To generate a collapsed scene, furniture is toppled, debris \cite{frost2025rubblesim} is dropped, or ceiling slabs are released onto the walls and the furniture, and the scene is simulated until all bodies come to rest.
One to three human models \cite{gonzalez2020rocketbox} are then placed in lying, sitting or trapped poses. In 2,081 scenes of Slab, at least half of the body of a person is under a slab.
RubbleRoom also provides 486,462 pairs of a start position and a person. As shown in Fig.~\ref{fig:rubbleroom}, each pair in every group of scenes is labeled Easy, Medium or Hard from the geometry of the passage, such as its length, width and height. The houses for training and test do not overlap.

\begin{table}[t]
\centering
\caption{Statistics of the RubbleRoom dataset}
\label{tab:rubbleroom}
\footnotesize\setlength{\tabcolsep}{2.6pt}
\begin{tabular}{lrrrrrrr}
\toprule
 & \multicolumn{3}{c}{Scenes} & \multicolumn{4}{c}{Start--person pairs} \\
\cmidrule(lr){2-4}\cmidrule(lr){5-8}
 & Training & Test & Total & Easy & Medium & Hard & Total \\
\midrule
Intact & 2,141 & 692 & 2,833 & 75,567 & 44,329 & 91,489 & 211,385 \\
Debris & 1,597 & 434 & 2,031 & 33,573 & 24,444 & 53,224 & 111,241 \\
Slab & 1,797 & 537 & 2,334 & 49,550 & 22,893 & 91,393 & 163,836 \\
\midrule
All & 5,535 & 1,663 & \textbf{7,198} & 158,690 & 91,666 & 236,106 & \textbf{486,462} \\
\bottomrule
\end{tabular}
\end{table}

\section{SnakeVLA}
\label{sec:method}

As shown in Fig.~\ref{fig:overview}, SnakeVLA consists of SnakeVL, SnakeMap and SnakeAct.
SnakeVL finds the target of the instruction from the low viewpoint of the snake robot. SnakeMap converts the target into the body-axis goal, and SnakeAct, a single whole-body policy, moves all joints toward it.
SnakeVL and SnakeAct are learned models, and SnakeMap is the middle layer that connects them.
As in the two-level framework of NaVILA \cite{cheng2025navila}, the VLM runs at a low frequency and the policy controls the joints at a high frequency. SnakeVL outputs a pixel once every few seconds, and SnakeAct generates the target angles of all joints at 50 Hz.
However, the two levels are connected by the body-axis goal instead of a motion command for the base.
The body-axis goal allows SnakeVL and SnakeAct to be trained separately. SnakeVL inherits the knowledge of a VLM pretrained with general images and text and is fine-tuned with rendered images, and SnakeAct is trained in a physics simulator. Therefore, pairs of language and joint motion, which are difficult to collect with a snake robot, are not required.
For the same reason, SnakeAct can be replaced without training SnakeVL again.

\subsection{Snake Robot Model}
The snake robot consists of $n+1$ links connected by $n$ joints, in which yaw joints and pitch joints are arranged alternately from the head.
Following our previous work, we use ${}^{c}\theta_i$ for the target angle sent to the $i$-th joint, and ${}^{m}\theta_i$ and ${}^{m}\tau_i$ for its measured angle and torque ($i = 1, 2, \dots, n$).
The robot has no wheels and moves by the friction between its body and the ground.
An RGB-D camera and an IMU are mounted in the head.

\subsection{SnakeVL: Learning to See from the Ground}
The target phrase in the instruction and the current head camera image are input to SnakeVL, which outputs one pixel on the target, or no pixel when the target is not in the image.
SnakeVL is fine-tuned from a pretrained VLM with low-rank adapters \cite{hu2022lora} in its language model, and the vision encoder is frozen. Since the output of SnakeVL is a pixel, other VLMs and fine-tuning methods can also be used in this framework.

The training images are rendered from the head camera of the simulated snake robot, both while it crawls and at random positions on the floor, so that SnakeVL learns the low and swinging viewpoint of this body.
The simulator provides the visible region of each person, and the skinning weights of the human models provide the regions of the head, the torso and the limbs. All labels are therefore generated without manual annotation.
In addition, images without the target are included, because the target is often out of the view of a camera near the ground, and a wrong pixel moves the whole body in a wrong direction.

\begin{figure}[t]
    \centering
    \includegraphics[width=\linewidth]{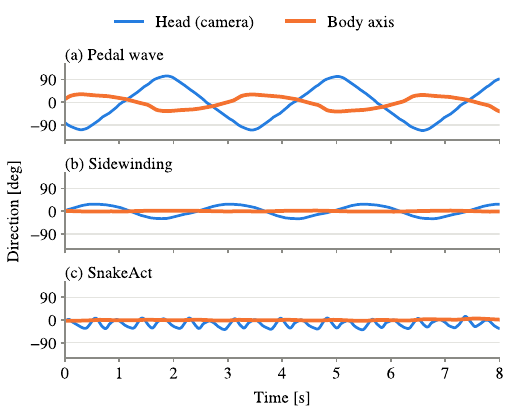}
    \caption{Direction of the head and of the body axis while a snake robot crawls with (a) the pedal wave, (b) sidewinding and (c) SnakeAct. The camera in the head swings with the locomotion, whereas the body axis, which is the first principal axis of the positions of all links, remains almost constant in sidewinding and SnakeAct.}
    \label{fig:swing}
\end{figure}

\subsection{SnakeMap: From a Pixel to the Body-Axis Goal}
As shown in Fig.~\ref{fig:swing}, the direction of the head changes in every cycle of the motion, and the direction of travel depends on the gait. We therefore express the goal with respect to the virtual chassis \cite{rollinson2012virtual}, which is a body frame aligned with the overall shape of the robot.
When the robot moves with SnakeAct, the head turns by 43$^{\circ}$ in every cycle, whereas the virtual chassis turns by 3$^{\circ}$. In the analytic gaits, the virtual chassis turns by 4$^{\circ}$ in sidewinding and by 67$^{\circ}$ in the pedal wave.
Let $\Sigma_h$ be a horizontal coordinate system that is fixed to the camera and rotates with the yaw motion of the head. The roll and pitch of the head are compensated for by using the IMU.
The pixel and its depth give the horizontal position $\bm{p} = [p_x, p_y]^{\top}$ of the target in $\Sigma_h$. The position $\bm{r}_i$ of the $i$-th link in $\Sigma_h$ is obtained from the joint angles ${}^{m}\theta_i$ by forward kinematics, and the positions of all links are arranged as
\begin{equation}
\bm{P} = \left[ \bm{r}_1 - \bar{\bm{r}},\; \ldots,\; \bm{r}_{n+1} - \bar{\bm{r}} \right]^{\top},
\label{eq:shape}
\end{equation}
where $\bar{\bm{r}}$ is the mean of $\bm{r}_i$. The first right singular vector of $\bm{P}$ is the first principal axis of the body. The body axis $\bm{a} = [a_x, a_y]^{\top}$ is defined as the horizontal component of this vector, and its sign is determined so that it points from the tail to the head.
The body-axis goal $(\theta, d)$ is expressed as
\begin{equation}
\theta = \mathrm{atan2}\left(a_x p_y - a_y p_x,\; a_x p_x + a_y p_y\right), \quad d = \left\| \bm{p} \right\| .
\label{eq:goal}
\end{equation}
Since $\bm{a}$ and $\bm{p}$ are expressed in the same coordinate system, Eq.~(\ref{eq:goal}) compensates for the yaw motion of the head, and $\theta$ does not depend on where the camera faces.
Between two outputs of SnakeVL, $\theta$ is updated in every control step by using the joint angles and the IMU. Therefore, SnakeAct can move the robot at a high frequency while SnakeVL runs once every few seconds.
When the robot is close to the target, the target leaves the image. In this case, the robot moves the remaining distance $d$ and stops.

When debris lies between the robot and the target, the direction of the target is not the direction to move. SnakeMap can therefore also plan a path. The depth images are accumulated in a map around the robot, and a Growing Neural Gas (GNG) \cite{fritzke1994growing}, which has been used for the navigation of a mobile robot in unknown terrain \cite{toda2023growing}, is grown on the floor that the body can pass.
The path with the lowest cost to the target is planned on this network, where the cost increases near obstacles, and $\theta$ is selected so that the body follows the path.

\subsection{SnakeAct: Learning to Move with the Whole Body}
\label{sec:policy}
SnakeAct is a policy $\pi$ that moves the whole body toward the body-axis goal. Let $o_t$ be the observation of $\pi$ at time $t$, which is expressed as
\begin{equation}
o_t = \left[ g_t,\; h_t,\; {}^{m}\bm{\theta}_t,\; {}^{m}\dot{\bm{\theta}}_t,\; {}^{m}\bm{\tau}_t,\; {}^{c}\bm{\theta}_{t-1},\; \phi_t,\; e_t \right],
\end{equation}
where $g_t$ contains the goal and the time since it was updated, $h_t$ is the head tilt, the bold symbols are the vectors of all joints, $\phi_t$ is the phase of an internal clock, and $e_t$ contains optional posture commands for the direction of the head and the bending amplitude, which are used to look aside while crawling.
The action $a_t$ is expressed as
\begin{equation}
a_t = \left[ {}^{c}\theta_{1}, \dots, {}^{c}\theta_{n},\; w_t \right],
\end{equation}
where $w_t$ changes the speed of the clock, so that the policy also adjusts the frequency of the motion.
The body behind the head cannot be seen from the head camera. Therefore, as in our previous work, the measured angles, velocities and torques of all joints are given to the policy as the response of the body to the environment.

SnakeAct is trained in three steps.
First, it is distilled from analytic gaits. The pedal wave, sidewinding and turning gaits are used as teachers according to the direction of the goal, and SnakeAct learns to reproduce their joint angles \cite{ross2011reduction}.
As a result, one policy represents all the gaits and changes between them continuously.
Second, SnakeAct is improved by Proximal Policy Optimization (PPO) \cite{schulman2017proximal} on flat ground, rubble, steps and rooms with narrow gaps and low ceilings. The reward is
\begin{equation}
r_t = r_{\mathrm{progress}} + r_{\mathrm{reach}} - r_{\mathrm{fall}} - r_{\mathrm{torque}} - r_{\mathrm{jitter}} - r_{\mathrm{level}} ,
\label{eq:reward}
\end{equation}
where the first two terms reward approaching and reaching the goal, and the other terms penalize falling over, large torque, jitter and the tilt of the head.
This step allows SnakeAct to learn more effective motions than the analytic gaits used as teachers.
Third, SnakeAct learns to follow the posture commands $e_t$ while it moves toward the goal. PPO is applied when a posture command is given, where rewards for following it and for preventing the links from rolling over are added, and the policy of the second step is imitated when no posture command is given, so that the locomotion is preserved.
Since falls are rare in this step, the simulation is reset to a state 1 to 3 s before a fall, and the training continues from this state.
The friction, the mass and the delays are randomized for the zero-shot sim-to-real transfer of SnakeAct. The parameters are shown in the Appendix.

\section{Experiments}
\label{sec:experiments}

In this section, we evaluate SnakeVLA in simulation and on a real snake robot. First, SnakeVLA is compared with existing VLN models on RubbleRoom. Second, it is applied to instructions that specify a part of the body. Third, the effect of each component of SnakeVLA is analyzed by an ablation study. Finally, SnakeVLA is deployed zero-shot on the real snake robot.

\subsection{Experimental Settings}
We used the snake robot UniteBoa, which has $n = 10$ joints and a length of 1.745 m. The distance between adjacent joints is 0.15 m, and the total mass is 11.68 kg. An Intel RealSense D435i is mounted in the head.
We used Molmo3-4B \cite{kim2026molmo3} as the pretrained VLM of SnakeVL. The target phrase given to SnakeVL was extracted from the instruction by rules. All methods were evaluated in MuJoCo \cite{todorov2012mujoco}.

In Table~\ref{tab:main}, 249 houses held out from the training of SnakeVLA were used: 126 from Training and 123 from Test in Table~\ref{tab:rubbleroom}. The target people of the former also appear in the training images of SnakeVL (seen people), whereas those of the latter do not (unseen people). The settings were determined in 106 other houses for validation.
Each method was tested in the 249 houses with three random seeds, which gives 747 trials: 252 in Intact, 243 in Debris and 252 in Slab.
The length of the shortest path to the person was 0.8 to 3.7 m at the start. In this evaluation, the trials were divided into Easy, Medium and Hard at the lengths of 1.5 m and 2.5 m, with 78 to 84 trials in each combination of scene and difficulty. The time limit was 60 s, or the time in which the robot travels this path at 0.03 m/s when it is longer.

A trial is successful when the robot stops within 0.30 m of the target person and can see the person.
Following the studies on VLN \cite{zhang2024navid,cheng2025navila}, we evaluated the Success Rate (SR), the Oracle Success Rate (OS), the Success weighted by Path Length (SPL), the Navigation Error (NE) and the fall rate.

\begin{figure*}[t]
    \centering
    \includegraphics[width=\textwidth]{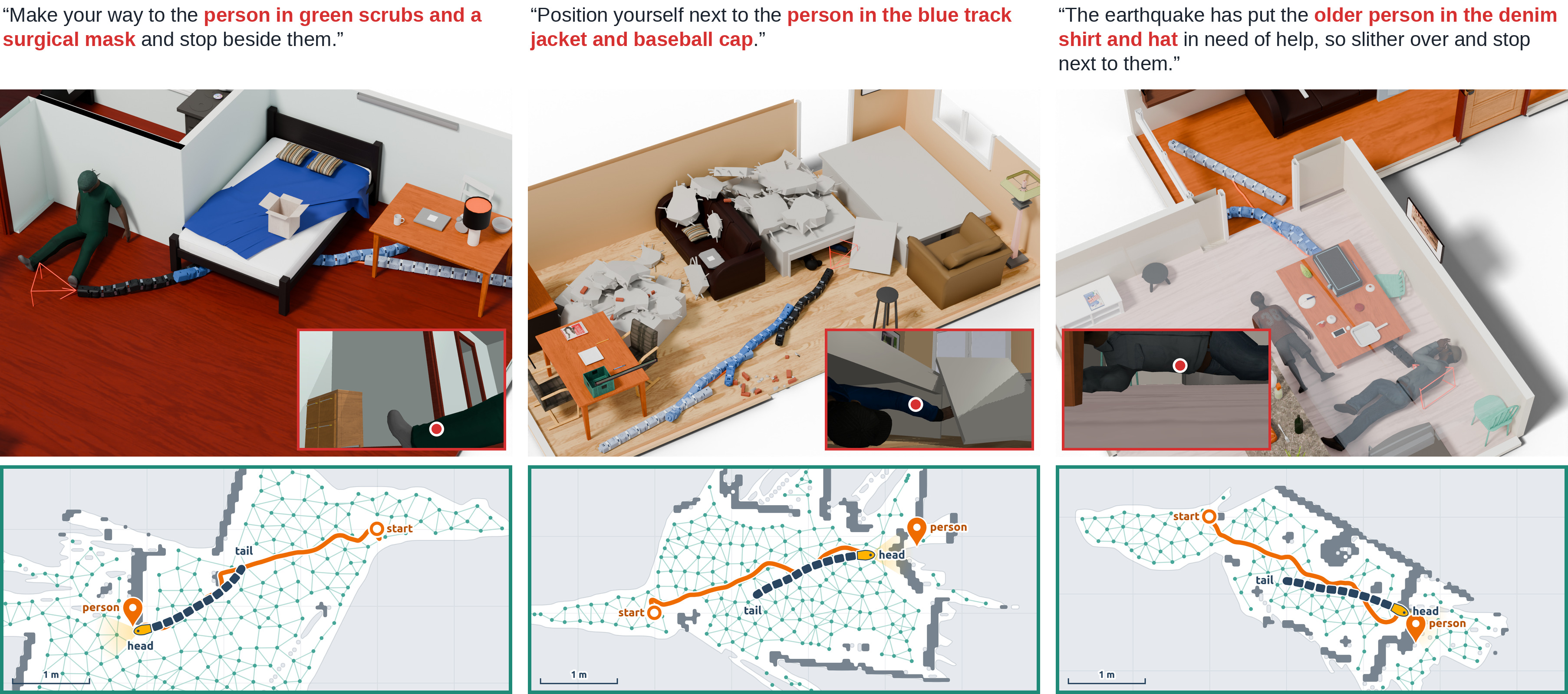}
    \caption{Examples of the motion generated by SnakeVLA in three validation houses: an intact room, a room with debris and a room under fallen slabs. The robot is drawn in black at the end of the motion and in blue at earlier times. Each inset shows an image of the head camera during the motion and the pixel given by SnakeVL. Bottom: the maps at the end of the motion computed from the depth images and the camera poses of the simulator, with the occupied cells (gray), the GNG (green) and the path of the head (orange).}
    \label{fig:sim}
\end{figure*}

\subsection{Baselines}
To the best of our knowledge, no other VLA model has been proposed for snake robots. We therefore compared SnakeVLA with four existing VLN models for other robots, NaVid \cite{zhang2024navid}, StreamVLN \cite{wei2026streamvln}, NaVILA \cite{cheng2025navila} and DualVLN \cite{wei2025ground}, which were evaluated zero-shot with their released weights, prompts and decoding, as in \cite{wang2025rethinking}.
Since these models output the motion of a mobile base, each output was converted into $(\theta, d)$ and executed by SnakeAct.

\begin{table*}[t]
\centering
\caption{Comparison and ablation on RubbleRoom (NE in m, others in \%). The best results are shown in bold.}
\label{tab:main}
\footnotesize\setlength{\tabcolsep}{2.6pt}
\begin{tabular}{lcccc>{\hspace{6pt}}cccc>{\hspace{6pt}}cccc>{\hspace{6pt}}ccccc}
\toprule
 & \multicolumn{4}{c}{Intact, SR $\uparrow$} & \multicolumn{4}{c}{Debris, SR $\uparrow$} & \multicolumn{4}{c}{Slab, SR $\uparrow$} & \multicolumn{5}{c}{Overall} \\
\cmidrule(lr){2-5}\cmidrule(lr){6-9}\cmidrule(lr){10-13}\cmidrule(lr){14-18}
Method & Easy & Medium & Hard & All & Easy & Medium & Hard & All & Easy & Medium & Hard & All & SR $\uparrow$ & OS $\uparrow$ & SPL $\uparrow$ & NE $\downarrow$ & Fall $\downarrow$ \\
\midrule
\multicolumn{18}{l}{\textit{Existing VLN models}} \\
NaVid \cite{zhang2024navid} & 0.0 & 0.0 & 1.2 & 0.4 & 0.0 & 0.0 & 0.0 & 0.0 & 0.0 & 0.0 & 0.0 & 0.0 & 0.1 & 2.9 & 0.1 & 2.89 & 0.3 \\
StreamVLN \cite{wei2026streamvln} & 0.0 & 1.2 & 0.0 & 0.4 & 0.0 & 0.0 & 0.0 & 0.0 & 0.0 & 0.0 & 1.2 & 0.4 & 0.3 & 2.9 & 0.1 & 3.79 & 1.2 \\
NaVILA \cite{cheng2025navila} & 11.9 & 2.4 & 0.0 & 4.8 & 1.2 & 1.3 & 2.4 & 1.6 & 4.8 & 2.4 & 0.0 & 2.4 & 2.9 & 11.4 & 1.5 & 2.15 & 0.3 \\
DualVLN \cite{wei2025ground} & 2.4 & 0.0 & 2.4 & 1.6 & 0.0 & 0.0 & 0.0 & 0.0 & 0.0 & 2.4 & 2.4 & 1.6 & 1.1 & 4.6 & 0.5 & 3.13 & 0.5 \\
\midrule
\multicolumn{18}{l}{\textit{Ablation of SnakeVLA}} \\
Goal in the camera frame & 73.8 & \textbf{72.6} & 65.5 & 70.6 & 42.0 & 51.3 & 46.4 & 46.5 & 70.2 & 54.8 & 44.0 & 56.3 & 58.0 & 71.0 & 41.6 & 0.92 & 0.3 \\
Gait selection & 35.7 & 31.0 & 32.1 & 32.9 & 7.4 & 21.8 & 11.9 & 13.6 & 33.3 & 23.8 & 20.2 & 25.8 & 24.2 & 54.1 & 10.7 & 1.13 & 0.8 \\
Pretrained VLM & 41.7 & 35.7 & 42.9 & 40.1 & 17.3 & 20.5 & 34.5 & 24.3 & 48.8 & 36.9 & 35.7 & 40.5 & 35.1 & 47.4 & 26.3 & 1.72 & 0.5 \\
\midrule
\rowcolor{gray!15}
SnakeVLA & \textbf{88.1} & \textbf{72.6} & \textbf{73.8} & \textbf{78.2} & \textbf{54.3} & \textbf{53.8} & \textbf{51.2} & \textbf{53.1} & \textbf{76.2} & \textbf{57.1} & \textbf{54.8} & \textbf{62.7} & \textbf{64.8} & \textbf{72.3} & \textbf{49.9} & \textbf{0.87} & \textbf{0.0} \\
\bottomrule
\end{tabular}
\end{table*}

\subsection{Results on RubbleRoom}
As shown in Table~\ref{tab:main}, SnakeVLA achieves a success rate of 64.8\% and outperforms the compared methods in all three groups of scenes. The success rates of the existing VLN models are at most 2.9\%, which shows that models developed for robots with a mobile base are difficult to transfer zero-shot to a snake robot. In addition, SnakeVLA did not fall over in any of the 747 trials.
Examples of the motion are shown in Fig.~\ref{fig:sim}. The robot passed under a bed, a table and fallen slabs, moved from one room to another, and distinguished the target person from another person in the same room.

SnakeVLA is also effective in the collapsed scenes. The success rate is 53.1\% in Debris and 62.7\% in Slab, compared with 78.2\% in Intact. In Hard, where the path to the person is 2.5 m or longer, the success rate is 59.9\%, compared with 73.1\% in Easy.
Furthermore, SnakeVLA generalizes to people who do not appear in the training images of SnakeVL. For the unseen people, the success rate is 53.7\% with SnakeVLA and 29.0\% with the pretrained VLM. For the seen people, it is 75.7\% and 41.0\%, respectively. The fine-tuning of SnakeVL is therefore effective for both.

\subsection{Navigation to a Part of the Body}
A rescuer often needs an image of a specific part of the body rather than of the whole person. We therefore designed 34 tasks in the collapsed scenes of 34 validation houses. The target was the head, the torso or a leg, and each task was performed twice. An image was considered clear when the robot stopped and the center of the image showed the specified part of the target person at a distance of 0.15 to 0.60 m.
As shown in Table~\ref{tab:parts}, SnakeVLA captures a clear image of the specified part in 31 of the 68 trials, which is more than three times the number obtained when the instruction does not contain the part. This result shows that SnakeVLA can bring the camera to the part that is described in the instruction.
The labels of the parts in the training of SnakeVL are also effective. Without them, the number decreases to 17, and the difference comes from the torso and the legs. SnakeVLA also captures the largest number of clear images without contact with the person.

\begin{table}[t]
\centering
\caption{Number of trials with a clear image of the specified part of the body (68 trials)}
\label{tab:parts}
\footnotesize\setlength{\tabcolsep}{3.4pt}
\begin{tabular}{lcc}
\toprule
 & \shortstack{Clear\\image} & \shortstack{Clear image\\without contact} \\
\midrule
Instruction without the part & 9 & 8 \\
SnakeVLA without part labels in training & 17 & 10 \\
SnakeVLA & \textbf{31} & \textbf{19} \\
\bottomrule
\end{tabular}
\end{table}

\subsection{Ablation Study}
To evaluate the effect of each component of SnakeVLA, we replaced SnakeMap, SnakeAct and SnakeVL in turn. As shown in Table~\ref{tab:main}, the success rate decreases in all cases, and the 95\% confidence intervals of the differences from SnakeVLA do not include zero.

In \textit{goal in the camera frame}, the direction of the pixel is used as $\theta$ without the conversion to the body axis.
The success rate decreases to 58.0\%. Since the head swings in every cycle, the goal in the camera frame also swings with the locomotion. This result shows that the body axis is a suitable reference of the goal for a snake robot.

In \textit{gait selection}, one of the analytic gaits is selected in every gait cycle according to the direction of the goal \cite{tesch2009parameterized}, in the same manner as the selection of a skill in SayCan \cite{ichter2023do}.
The success rate decreases to 24.2\%. SnakeVL also found a target in more images when the robot moved with SnakeAct, 47\% compared with 29\% with gait selection.

In \textit{pretrained VLM}, SnakeVL is replaced with the original Molmo3-4B.
The success rate decreases to 35.1\%, which shows the importance of the fine-tuning with images from the low viewpoint of the snake robot.

In these simulation experiments, $\theta$ is directed at the target itself. When $\theta$ is given by the path planned on the GNG from a single depth image, the success rate is 61.7\%, which is slightly lower.

\begin{figure*}[t]
    \centering
    \includegraphics[width=\textwidth]{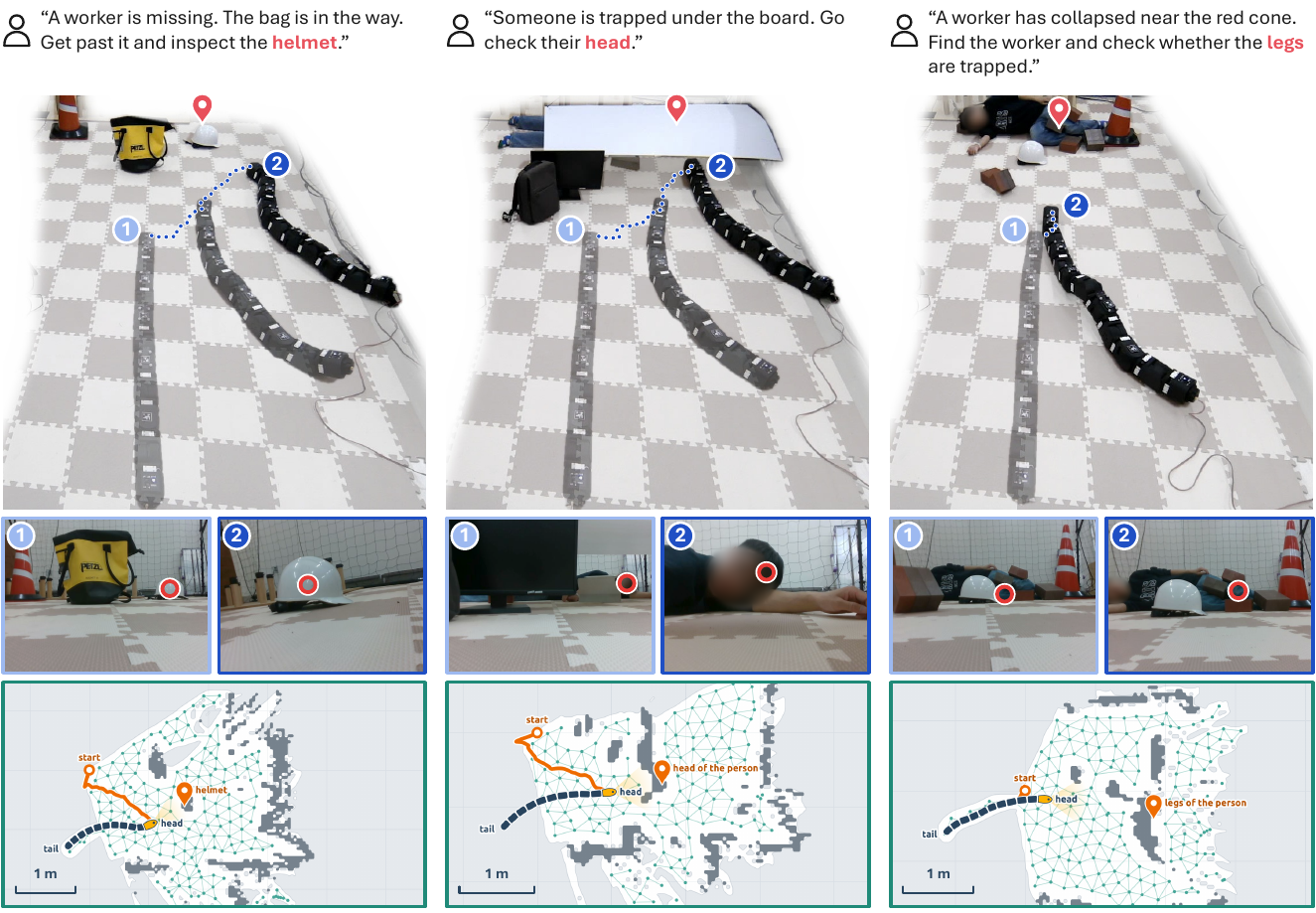}
    \caption{Zero-shot deployment of SnakeVLA on a real snake robot with three instructions. The robot is shown at the start (1) and when it took the last image (2), and also halfway in the left and middle examples. The dotted lines are the paths of the head, and the red circles are the pixels given by SnakeVLA. Bottom: the maps at (2) computed from the recorded images, with the occupied cells (gray), the GNG (green) and the path of the head (orange).}
    \label{fig:real}
\end{figure*}

\subsection{Zero-Shot Sim-to-Real Transfer}
We deployed SnakeVLA zero-shot on the real snake robot without fine-tuning on real-world data.
SnakeMap planned the path on the GNG, which was grown on the map of the depth images.
SnakeMap and SnakeAct ran on an Intel Core i7-13620H CPU, and SnakeVL ran on an NVIDIA RTX 4090 GPU.

Three examples are shown in Fig.~\ref{fig:real}. In the first example, a bag stood in front of the robot, and a helmet lay behind it on the right. In the second example, a person lay under a board, which occluded the head of the person from above, whereas the head was visible from the camera near the floor. In the third example, bricks lay on the legs of a person, and the operator can judge from the image whether the legs are trapped. Fig.~\ref{fig:teaser} shows another trial with the instruction of the second example, in which the head was mostly occluded at the start.
After an instruction was given, the robot moved autonomously. When the target was not found in the first image, the robot turned its head to the left and the right to search for it, and started to move when the target or a part of the person was found. During the motion, SnakeVL ran every few seconds and the body-axis goal was updated.

In all examples, the robot approached the target, stopped autonomously, and captured an image of the target. The robot moved at a quarter of the speed used in simulation, and stopped at a horizontal distance of 0.62 m from the helmet after 168 s, 0.61 m from the head after 189 s, and 1.44 m from the legs after 103 s.
These results show that SnakeVLA trained in simulation can guide a real snake robot to the target of a natural language instruction.

\section{Conclusion}
\label{sec:conclusion}

In this paper, we presented SnakeVLA, the first VLA model for snake robots. From an instruction and the images of the onboard camera, SnakeVLA generates the motion of all joints.
A snake robot has no base that carries the camera and follows a velocity command. We therefore expressed the target with respect to the body axis and trained a single whole-body policy that moves all joints toward it.
The experimental results showed that SnakeVLA guides a snake robot to a person, and to a part of the body, by using its onboard sensors, and that SnakeVLA trained entirely in simulation can be transferred zero-shot to a real snake robot.
The body-axis goal is defined independently of the number of joints, and SnakeVLA can therefore be applied to snake robots with different numbers of joints by training SnakeAct for each robot. This work is a step toward foundation models for snake robots.
Future work will extend SnakeVLA to more complex real-world environments.

\section*{Acknowledgment}
This work was supported in part by the Next-Generation Research Institute Grant Program (Type C: Research Hub Acceleration) of Okayama University, in part by JSPS KAKENHI Grant Number JP26K21350, and in part by the Tsugawa Foundation. The authors would like to thank Zhongkai Gu of Tohoku University for the helpful discussions, and the authors of the datasets and the compared methods for making their code publicly available.

\bibliographystyle{IEEEtran}
\bibliography{bibliography}

\begin{thebibliography}{10}
\providecommand{\url}[1]{#1}
\csname url@samestyle\endcsname
\providecommand{\newblock}{\relax}
\providecommand{\bibinfo}[2]{#2}
\providecommand{\BIBentrySTDinterwordspacing}{\spaceskip=0pt\relax}
\providecommand{\BIBentryALTinterwordstretchfactor}{4}
\providecommand{\BIBentryALTinterwordspacing}{\spaceskip=\fontdimen2\font plus
\BIBentryALTinterwordstretchfactor\fontdimen3\font minus
  \fontdimen4\font\relax}
\providecommand{\BIBforeignlanguage}[2]{{%
\expandafter\ifx\csname l@#1\endcsname\relax
\typeout{** WARNING: IEEEtran.bst: No hyphenation pattern has been}%
\typeout{** loaded for the language `#1'. Using the pattern for}%
\typeout{** the default language instead.}%
\else
\language=\csname l@#1\endcsname
\fi
#2}}
\providecommand{\BIBdecl}{\relax}
\BIBdecl

\bibitem{whitman2018snake}
J.~Whitman, N.~Zevallos, M.~Travers, and H.~Choset, ``Snake robot urban search
  after the 2017 {Mexico City} earthquake,'' in \emph{2018 IEEE International
  Symposium on Safety, Security, and Rescue Robotics (SSRR)}.\hskip 1em plus
  0.5em minus 0.4em\relax IEEE, 2018, pp. 1--6.

\bibitem{anderson2018vision}
P.~Anderson, Q.~Wu, D.~Teney, J.~Bruce, M.~Johnson, N.~S{\"u}nderhauf, I.~Reid,
  S.~Gould, and A.~van~den Hengel, ``Vision-and-language navigation:
  Interpreting visually-grounded navigation instructions in real
  environments,'' in \emph{2018 IEEE/CVF Conference on Computer Vision and
  Pattern Recognition}.\hskip 1em plus 0.5em minus 0.4em\relax IEEE, 2018, pp.
  3674--3683.

\bibitem{cheng2025navila}
A.-C. Cheng, Y.~Ji, Z.~Yang, Z.~Gongye, X.~Zou, J.~Kautz, E.~B{\i}y{\i}k,
  H.~Yin, S.~Liu, and X.~Wang, ``{NaVILA}: Legged robot vision-language-action
  model for navigation,'' in \emph{Robotics: Science and Systems}, 2025.

\bibitem{sun2026autofly}
X.~Sun, W.~Si, W.~Ni, Y.~Li, D.~Wu, F.~Xie, R.~Guan, H.-Y. Xu, H.~Ding, Y.~Wu,
  Y.~Yue \emph{et~al.}, ``{AutoFly}: Vision-language-action model for {UAV}
  autonomous navigation in the wild,'' in \emph{International Conference on
  Learning Representations (ICLR)}, 2026.

\bibitem{rollinson2012virtual}
D.~Rollinson, A.~Buchan, and H.~Choset, ``Virtual chassis for snake robots:
  Definition and applications,'' \emph{Advanced Robotics}, vol.~26, no.~17, pp.
  2043--2064, 2012.

\bibitem{travers2016shape}
M.~J. Travers, J.~Whitman, P.~E. Schiebel, D.~I. Goldman, and H.~Choset,
  ``Shape-based compliance in locomotion,'' in \emph{Robotics: Science and
  Systems}, vol.~12, 2016.

\bibitem{krantz2020beyond}
J.~Krantz, E.~Wijmans, A.~Majumdar, D.~Batra, and S.~Lee, ``Beyond the
  nav-graph: Vision-and-language navigation in continuous environments,'' in
  \emph{European Conference on Computer Vision}.\hskip 1em plus 0.5em minus
  0.4em\relax Springer, 2020, pp. 104--120.

\bibitem{zhang2024navid}
J.~Zhang, K.~Wang, R.~Xu, G.~Zhou, Y.~Hong, X.~Fang, Q.~Wu, Z.~Zhang, and
  H.~Wang, ``{NaVid}: Video-based {VLM} plans the next step for
  vision-and-language navigation,'' in \emph{Robotics: Science and Systems},
  2024.

\bibitem{wei2026streamvln}
M.~Wei, C.~Wan, X.~Yu, T.~Wang, Y.~Yang, X.~Mao, C.~Zhu, W.~Cai, H.~Wang,
  Y.~Chen, X.~Liu, and J.~Pang, ``{StreamVLN}: Streaming vision-and-language
  navigation via {SlowFast} context modeling,'' in \emph{2026 IEEE
  International Conference on Robotics and Automation (ICRA)}.\hskip 1em plus
  0.5em minus 0.4em\relax IEEE, 2026, pp. 22\,174--22\,181.

\bibitem{wei2025ground}
M.~Wei, C.~Wan, J.~Peng, X.~Yu, Y.~Yang, D.~Feng, W.~Cai, C.~Zhu, T.~Wang,
  J.~Pang, and X.~Liu, ``Ground slow, move fast: A dual-system foundation model
  for generalizable vision-and-language navigation,'' in \emph{International
  Conference on Learning Representations}, 2026, pp. 12\,380--12\,396.

\bibitem{liu2023aerialvln}
S.~Liu, H.~Zhang, Y.~Qi, P.~Wang, Y.~Zhang, and Q.~Wu, ``{AerialVLN}:
  Vision-and-language navigation for {UAVs},'' in \emph{2023 IEEE/CVF
  International Conference on Computer Vision (ICCV)}.\hskip 1em plus 0.5em
  minus 0.4em\relax IEEE, 2023, pp. 15\,338--15\,348.

\bibitem{wang2025towards}
X.~Wang, D.~Yang, Z.~Wang, H.~Kwan, J.~Chen, W.~Wu, H.~Li, Y.~Liao, and S.~Liu,
  ``Towards realistic {UAV} vision-language navigation: Platform, benchmark,
  and methodology,'' in \emph{International Conference on Learning
  Representations}, 2025, pp. 7292--7310.

\bibitem{wang2025rethinking}
L.~Wang, X.~Xia, H.~Zhao, H.~Wang, T.~Wang, Y.~Chen, C.~Liu, Q.~Chen, and
  J.~Pang, ``Rethinking the embodied gap in vision-and-language navigation: A
  holistic study of physical and visual disparities,'' in \emph{2025 IEEE/CVF
  International Conference on Computer Vision (ICCV)}.\hskip 1em plus 0.5em
  minus 0.4em\relax IEEE, 2025, pp. 9455--9465.

\bibitem{ichter2023do}
B.~Ichter, A.~Brohan, Y.~Chebotar, C.~Finn, K.~Hausman, A.~Herzog, D.~Ho,
  J.~Ibarz, A.~Irpan, E.~Jang \emph{et~al.}, ``Do as {I} can, not as {I} say:
  Grounding language in robotic affordances,'' in \emph{Conference on Robot
  Learning (CoRL)}, ser. Proceedings of Machine Learning Research, vol. 205,
  2023, pp. 287--318.

\bibitem{tang2023saytap}
Y.~Tang, W.~Yu, J.~Tan, H.~Zen, A.~Faust, and T.~Harada, ``{SayTap}: Language
  to quadrupedal locomotion,'' in \emph{Conference on Robot Learning (CoRL)},
  ser. Proceedings of Machine Learning Research, vol. 229, 2023, pp.
  3556--3570.

\bibitem{brohan2023rt}
A.~Brohan, N.~Brown, J.~Carbajal, Y.~Chebotar, X.~Chen, K.~Choromanski,
  T.~Ding, D.~Driess, A.~Dubey, C.~Finn \emph{et~al.}, ``{RT-2}:
  Vision-language-action models transfer web knowledge to robotic control,''
  \emph{arXiv preprint arXiv:2307.15818}, 2023.

\bibitem{kim2025openvla}
M.~J. Kim, K.~Pertsch, S.~Karamcheti, T.~Xiao, A.~Balakrishna, S.~Nair,
  R.~Rafailov, E.~P. Foster, P.~R. Sanketi, Q.~Vuong \emph{et~al.},
  ``{OpenVLA}: An open-source vision-language-action model,'' in
  \emph{Proceedings of The 8th Conference on Robot Learning (CoRL)}, 2025, pp.
  2679--2713.

\bibitem{black2025pi0}
K.~Black, N.~Brown, D.~Driess, A.~Esmail, M.~Equi, C.~Finn, N.~Fusai, L.~Groom,
  K.~Hausman, B.~Ichter \emph{et~al.}, ``$\pi_0$: A vision-language-action flow
  model for general robot control,'' in \emph{Robotics: Science and Systems},
  2025.

\bibitem{ding2024quar}
P.~Ding, H.~Zhao, W.~Zhang, W.~Song, M.~Zhang, S.~Huang, N.~Yang, and D.~Wang,
  ``{QUAR-VLA}: Vision-language-action model for quadruped robots,'' in
  \emph{European Conference on Computer Vision}.\hskip 1em plus 0.5em minus
  0.4em\relax Springer, 2024, pp. 352--367.

\bibitem{xue2025leverb}
H.~Xue, X.~Huang, D.~Niu, Q.~Liao, T.~Kragerud, J.~T. Gravdahl, X.~B. Peng,
  G.~Shi, T.~Darrell, K.~Sreenath \emph{et~al.}, ``{LeVERB}: Humanoid
  whole-body control with latent vision-language instruction,'' \emph{arXiv
  preprint arXiv:2506.13751}, 2025.

\bibitem{liu2026swim}
T.~Liu, A.~P.~P. Aung, J.~Xiong, S.~Ma, B.~An, K.~Wu, and S.~Jayavelu,
  ``{SWIM}: Vision-language-grounded soft whole-body interactive
  manipulation,'' \emph{arXiv preprint arXiv:2609.17035}, 2026.

\bibitem{su2025bridging}
H.~Su, C.~Meo, F.~Stella, A.~Peirone, K.~Junge, and J.~Hughes, ``Bridging
  embodiment gaps: Deploying vision-language-action models on soft robots,''
  \emph{arXiv preprint arXiv:2510.17369}, 2025.

\bibitem{hu2025see}
C.~Y. Hu, Y.-S. Lin, Y.~Lee, C.-H. Su, J.-Y. Lee, S.-R. Tsai, C.-Y. Lin, K.-W.
  Chen, T.-W. Ke, and Y.-L. Liu, ``See, point, fly: A learning-free {VLM}
  framework for universal unmanned aerial navigation,'' in \emph{Conference on
  Robot Learning}.\hskip 1em plus 0.5em minus 0.4em\relax PMLR, 2025, pp.
  4697--4708.

\bibitem{castro2026vamos}
M.~{Guaman Castro}, S.~Rajagopal, D.~Gorbatov, M.~Schmittle, R.~Baijal,
  O.~Zhang, R.~Scalise, S.~Talia, E.~Romig, C.~de~Melo, B.~Boots, and A.~Gupta,
  ``{VAMOS}: A hierarchical vision-language-action model for
  capability-modulated and steerable navigation,'' \emph{IEEE Robotics and
  Automation Letters}, vol.~11, no.~11, pp. 13\,055--13\,062, 2026.

\bibitem{bao2026goal2pixel}
M.~Bao, Y.~Cai, H.~Xu, Z.~Li, J.~He, J.~Tang, C.~Lv, J.~Zhang, Y.~Xie, and
  W.~Wang, ``{Goal2Pixel}: Grounding goals to pixels for vision-language
  navigation,'' \emph{arXiv preprint arXiv:2606.01621}, 2026.

\bibitem{hirose1993biologically}
S.~Hirose, \emph{Biologically Inspired Robots: Snake-Like Locomotors and
  Manipulators}.\hskip 1em plus 0.5em minus 0.4em\relax Oxford, U.K.: Oxford
  University Press, 1993.

\bibitem{burdick1993sidewinding}
J.~W. Burdick, J.~Radford, and G.~S. Chirikjian, ``A `sidewinding' locomotion
  gait for hyper-redundant robots,'' in \emph{Proceedings of the 1993 IEEE
  International Conference on Robotics and Automation}.\hskip 1em plus 0.5em
  minus 0.4em\relax IEEE, 1993, pp. 101--106.

\bibitem{kamegawa2009realization}
T.~Kamegawa, T.~Harada, and A.~Gofuku, ``Realization of cylinder climbing
  locomotion with helical form by a snake robot with passive wheels,'' in
  \emph{2009 IEEE International Conference on Robotics and Automation}.\hskip
  1em plus 0.5em minus 0.4em\relax IEEE, 2009, pp. 3067--3072.

\bibitem{tesch2009parameterized}
M.~Tesch, K.~Lipkin, I.~Brown, R.~Hatton, A.~Peck, J.~Rembisz, and H.~Choset,
  ``Parameterized and scripted gaits for modular snake robots,'' \emph{Advanced
  Robotics}, vol.~23, no.~9, pp. 1131--1158, 2009.

\bibitem{takemori2018gait}
T.~Takemori, M.~Tanaka, and F.~Matsuno, ``Gait design for a snake robot by
  connecting curve segments and experimental demonstration,'' \emph{IEEE
  Transactions on Robotics}, vol.~34, no.~5, pp. 1384--1391, 2018.

\bibitem{takemori2018ladder}
------, ``Ladder climbing with a snake robot,'' in \emph{2018 IEEE/RSJ
  International Conference on Intelligent Robots and Systems (IROS)}.\hskip 1em
  plus 0.5em minus 0.4em\relax IEEE, 2018, pp. 1--9.

\bibitem{hatton2011geometric}
R.~L. Hatton and H.~Choset, ``Geometric motion planning: The local connection,
  {Stokes}’ theorem, and the importance of coordinate choice,'' \emph{The
  International Journal of Robotics Research}, vol.~30, no.~8, pp. 988--1014,
  2011.

\bibitem{travers2018shape}
M.~Travers, J.~Whitman, and H.~Choset, ``Shape-based coordination in locomotion
  control,'' \emph{The International Journal of Robotics Research}, vol.~37,
  no.~10, pp. 1253--1268, 2018.

\bibitem{wang2020directional}
T.~Wang, J.~Whitman, M.~Travers, and H.~Choset, ``Directional compliance in
  obstacle-aided navigation for snake robots,'' in \emph{2020 American Control
  Conference (ACC)}.\hskip 1em plus 0.5em minus 0.4em\relax IEEE, 2020, pp.
  2458--2463.

\bibitem{wang_hybrid_2022}
Y.~Wang, T.~Kamegawa, and A.~Gofuku, ``Hybrid force-position control method for
  a snake robot climbing in crowded pipes,'' in \emph{2022 5th International
  Symposium on Swarm Behavior and Bio-Inspired Robotics}, 2022, pp. 1756--1761.

\bibitem{wang2023Joint}
Y.~Wang, Y.~Shimizu, T.~Kamegawa, and A.~Gofuku, ``Joint states feedback adapt
  control for snake robots that move on random poles environments,'' in
  \emph{2023 6th International Symposium on Swarm Behavior and Bio-Inspired
  Robotics}, 2023, pp. 1562--1567.

\bibitem{wang2024fault}
Y.~Wang, Y.~Shimizu, J.~Wu, Y.~Wang, T.~Kamegawa, A.~Gofuku, and H.~Asama,
  ``Fault-tolerant joint state feedback adaptive control for snake robots that
  move through random pole environments,'' \emph{Advanced Robotics}, vol.~38,
  no.~13, pp. 880--895, 2024.

\bibitem{sartoretti2018distributed}
G.~Sartoretti, Y.~Shi, W.~Paivine, M.~Travers, and H.~Choset, ``Distributed
  learning for the decentralized control of articulated mobile robots,'' in
  \emph{2018 IEEE International Conference on Robotics and Automation
  (ICRA)}.\hskip 1em plus 0.5em minus 0.4em\relax IEEE, 2018, pp. 3789--3794.

\bibitem{bing2020perception}
Z.~Bing, C.~Lemke, F.~O. Morin, Z.~Jiang, L.~Cheng, K.~Huang, and A.~Knoll,
  ``Perception-action coupling target tracking control for a snake robot via
  reinforcement learning,'' \emph{Frontiers in Neurorobotics}, vol.~14, p.
  591128, 2020.

\bibitem{liu2023cpg}
X.~Liu, C.~D. Onal, and J.~Fu, ``Reinforcement learning of {CPG}-regulated
  locomotion controller for a soft snake robot,'' \emph{IEEE Transactions on
  Robotics}, vol.~39, no.~5, pp. 3382--3401, 2023.

\bibitem{jiang2024tactile}
S.~Jiang, A.~Salagame, A.~Ramezani, and L.~L. Wong, ``Snake robot with tactile
  perception navigates on large-scale challenging terrain,'' in \emph{2024 IEEE
  International Conference on Robotics and Automation (ICRA)}.\hskip 1em plus
  0.5em minus 0.4em\relax IEEE, 2024, pp. 5090--5096.

\bibitem{tsuruhara2026learning}
K.~Tsuruhara, R.~Ariizumi, and M.~Tanaka, ``Learning snake robot locomotion
  over challenging terrain with adversarial motion priors,'' \emph{arXiv
  preprint arXiv:2612.40509}, 2026.

\bibitem{lim2026stabilization}
S.~Lim, J.~Song, S.~Lee, T.~Kim, and D.~Yun, ``3-{DoF} snake robot head
  stabilization for visual navigation using a coaxial spherical parallel
  manipulator,'' \emph{IEEE Robotics and Automation Letters}, vol.~11, no.~10,
  pp. 12\,136--12\,143, 2026.

\bibitem{casement2023vui}
S.~Casement, Y.~Shen, and M.~Zhang, ``A {VUI} foundation and performance
  validation for voice-to-motion control of snake-like robots,'' in \emph{2023
  IEEE International Conference on Robotics and Biomimetics (ROBIO)}.\hskip 1em
  plus 0.5em minus 0.4em\relax IEEE, 2023, pp. 1--6.

\bibitem{ding2026firenav}
H.~Ding, X.~Chen, J.~Dong, and J.~Pan, ``{FireNav}: Decision-oriented
  reconstruction evidence routing for vision-language navigation in indoor fire
  environments,'' \emph{arXiv preprint arXiv:2610.15595}, 2026.

\bibitem{zhou2026mapnavbench}
M.~Zhou, L.~Zhang, and D.~Song, ``{MapNavBench}: Diagnosing navigation with
  vision-language models under map-to-world gaps,'' \emph{arXiv preprint
  arXiv:2612.45578}, 2026.

\bibitem{kolve2017ai2}
E.~Kolve, R.~Mottaghi, W.~Han, E.~VanderBilt, L.~Weihs, A.~Herrasti, M.~Deitke,
  K.~Ehsani, D.~Gordon, Y.~Zhu \emph{et~al.}, ``{AI2-THOR}: An interactive {3D}
  environment for visual {AI},'' \emph{arXiv preprint arXiv:1712.05474}, 2017.

\bibitem{deitke2022procthor}
M.~Deitke, E.~VanderBilt, A.~Herrasti, L.~Weihs, J.~Salvador, K.~Ehsani,
  W.~Han, E.~Kolve, A.~Farhadi, A.~Kembhavi, and R.~Mottaghi, ``{ProcTHOR}:
  Large-scale embodied {AI} using procedural generation,'' in \emph{Advances in
  Neural Information Processing Systems}, vol.~35, 2022, pp. 5982--5994.

\bibitem{kim2026molmospaces}
Y.~Kim, W.~Pumacay, O.~Rayyan, M.~Argus, W.~Han, E.~VanderBilt, J.~Salvador,
  A.~Deshpande, R.~Hendrix, S.~Jauhri \emph{et~al.}, ``{MolmoSpaces}: A
  large-scale open ecosystem for robot navigation and manipulation,''
  \emph{arXiv preprint arXiv:2602.11337}, 2026.

\bibitem{frost2025rubblesim}
C.~Frost, C.~Council, M.~McGuinness, and N.~Hanson, ``{RubbleSim}: A
  photorealistic structural collapse simulator for confined space mapping,'' in
  \emph{2025 IEEE International Symposium on Safety Security Rescue Robotics
  (SSRR)}.\hskip 1em plus 0.5em minus 0.4em\relax IEEE, 2025, pp. 215--220.

\bibitem{gonzalez2020rocketbox}
M.~Gonzalez-Franco, E.~Ofek, Y.~Pan, A.~Antley, A.~Steed, B.~Spanlang,
  A.~Maselli, D.~Banakou, N.~Pelechano, S.~Orts-Escolano \emph{et~al.}, ``The
  {Rocketbox} library and the utility of freely available rigged avatars,''
  \emph{Frontiers in Virtual Reality}, vol.~1, p. 561558, 2020.

\bibitem{hu2022lora}
E.~J. Hu, Y.~Shen, P.~Wallis, Z.~Allen-Zhu, Y.~Li, S.~Wang, L.~Wang, and
  W.~Chen, ``{LoRA}: Low-rank adaptation of large language models,'' in
  \emph{International Conference on Learning Representations (ICLR)}, 2022.

\bibitem{fritzke1994growing}
B.~Fritzke, ``A growing neural gas network learns topologies,'' in
  \emph{Advances in Neural Information Processing Systems}, vol.~7, 1994, pp.
  625--632.

\bibitem{toda2023growing}
Y.~Toda, K.~Ozasa, and T.~Matsuno, ``Growing neural gas based navigation system
  in unknown terrain environment for an autonomous mobile robot,''
  \emph{Artificial Life and Robotics}, vol.~28, no.~1, pp. 76--88, 2023.

\bibitem{ross2011reduction}
S.~Ross, G.~Gordon, and D.~Bagnell, ``A reduction of imitation learning and
  structured prediction to no-regret online learning,'' in \emph{Proceedings of
  the Fourteenth International Conference on Artificial Intelligence and
  Statistics}.\hskip 1em plus 0.5em minus 0.4em\relax JMLR Workshop and
  Conference Proceedings, 2011, pp. 627--635.

\bibitem{schulman2017proximal}
J.~Schulman, F.~Wolski, P.~Dhariwal, A.~Radford, and O.~Klimov, ``Proximal
  policy optimization algorithms,'' \emph{arXiv preprint arXiv:1707.06347},
  2017.

\bibitem{kim2026molmo3}
C.~D. Kim, S.~Lee, C.~Clark, H.~Yun, J.~Son, S.~Choi, Y.~Jung, T.~Anderson,
  S.~Lee, W.~Huang \emph{et~al.}, ``{Molmo3}: Unifying visual grounding and
  {3D} understanding in a fully open vision-language model,'' Allen Institute
  for AI, Tech. Rep., 2026.

\bibitem{todorov2012mujoco}
E.~Todorov, T.~Erez, and Y.~Tassa, ``{MuJoCo}: A physics engine for model-based
  control,'' in \emph{2012 IEEE/RSJ International Conference on Intelligent
  Robots and Systems}.\hskip 1em plus 0.5em minus 0.4em\relax IEEE, 2012, pp.
  5026--5033.

\end{thebibliography}

\makeatletter\setlength{\@fptop}{0pt}\makeatother
\appendix
\label{sec:appendix}
The training parameters of SnakeAct are shown in Table~\ref{tab:params}. SnakeAct has two hidden layers with 512 units and was trained in 4,096 parallel environments. In this training and on the real robot, the direction from the tail link to the head link was used as $\bm{a}$, whereas the first principal axis was used in the simulation experiments.
SnakeVL was trained on 22,000 samples drawn from about 16,000 question-answer pairs, and the rank of its adapters was 16.

\begin{table}[!h]
\centering
\caption{Training parameters of SnakeAct}
\label{tab:params}
\footnotesize\renewcommand{\arraystretch}{0.92}
\begin{tabular}{ll}
\toprule
Parameter & Value \\
\midrule
Reward weights: progress, reach, fall & 0.1, 1, 120 \\
Reward weights: torque, jitter, level & 0.12, 6, 0.02 \\
Reward weights: posture, rolling over & 0.2, 0.06 \\
PPO discount, GAE parameter, clipping & 0.995, 0.95, 0.2 \\
Ground friction coefficient & 0.2 to 0.4 \\
Total mass & 10.5 to 15.2 kg \\
Joint dry friction & 0.05 to 0.5 N$\cdot$m \\
Joint command delay, IMU delay & 40 to 80 ms, 0 to 0.6 s \\
\bottomrule
\end{tabular}
\end{table}

\end{document}